\documentclass{article}
\usepackage{arxiv}
\usepackage{fontspec}
\newfontfamily\cjkfont{NotoSerifCJKtc-Regular.otf}[Path=fonts/] 
\newcommand{\cjk}[1]{{\cjkfont #1}}
\usepackage{graphicx}
\usepackage{booktabs}
\usepackage{tabularx}
\usepackage{array}
\usepackage{caption}
\usepackage{setspace}
\usepackage{placeins}
\usepackage{flafter}

\usepackage{lineno}
\usepackage{microtype}
\usepackage{url}
\usepackage[hidelinks]{hyperref}
\newcommand{\sbbpage}[3]{\href{https://digital.staatsbibliothek-berlin.de/werkansicht?PPN=#1\&PHYSID=PHYS_#2}{#3}}
\newcolumntype{L}[1]{>{\raggedright\arraybackslash}p{#1}}
\newcolumntype{R}[1]{>{\raggedleft\arraybackslash}p{#1}}

\newif\ifsnapp \snappfalse

\renewcommand{\shorttitle}{One million annotated historical Manchu word images}
\title{One million annotated historical Manchu word images from the Staatsbibliothek zu Berlin}
\author{Yan Hon Michael Chung$^{1,*}$ and Hanlin Wang$^{2}$\\[6pt]
\normalsize $^{1}$Division of Humanities, The Hong Kong University of Science and Technology,\\
\normalsize Clear Water Bay, Hong Kong SAR, China\\
\normalsize $^{2}$School of Engineering, The Hong Kong University of Science and Technology,\\
\normalsize Clear Water Bay, Hong Kong SAR, China\\
\normalsize $^{*}$Corresponding author: hmichung@ust.hk (ORCID 0000-0001-7083-0550)}
\date{}

\begin{document}
\maketitle

\begin{abstract}
Manchu was a principal language of the Qing dynasty (1636--1912), yet optical character recognition for its script has been held back by the absence of large annotated corpora. We present Tanggv Tumen, a dataset of 1,016,135 word images with romanized transcriptions, gathered from 15 Manchu titles digitized by the Staatsbibliothek zu Berlin, comprising woodblock prints from the mid-seventeenth to the nineteenth century and one manuscript. The images were labeled by the unanimous agreement of three recognizers of different architectures; a random audit places image-level label accuracy at 99.2\%. The images represent 30,091 word forms and are released with source page, detector confidence and raw recognizer outputs, together with a fixed data split. Tanggv-CRNN, a convolutional recurrent network trained from scratch on the training partition, reaches 97.9\% word accuracy on Tanggv-OOD, an external validation set of 3,123 images from Qing palace memorials, manuscripts, and printed materials; both are released with the dataset.
\end{abstract}

\section*{Background \& Summary}
Manchu was one of the principal languages of the Qing dynasty (1636--1912), the last imperial dynasty of China. A Tungusic language, it was written in a vertical alphabetic script adapted from Mongolian in 1599 and reformed with diacritics in 1632 (Fig.~1) [1]. Although Manchu is now classified as critically endangered by UNESCO [2], a vast body of historical records survives from the Qing period. Since the 1980s, historians have demonstrated that Manchu records often contain information absent from their Chinese counterparts and that entire categories of Qing documents exist only in Manchu [3--6]. In recent years, archives and libraries have digitized large parts of these holdings, making them increasingly accessible for historical research. The Staatsbibliothek zu Berlin (SBB), whose Manchu collection comprises around 550 titles, has made 406 Manchu items available online [7].

\begin{figure}[!htb]
\centering
\includegraphics[width=\textwidth]{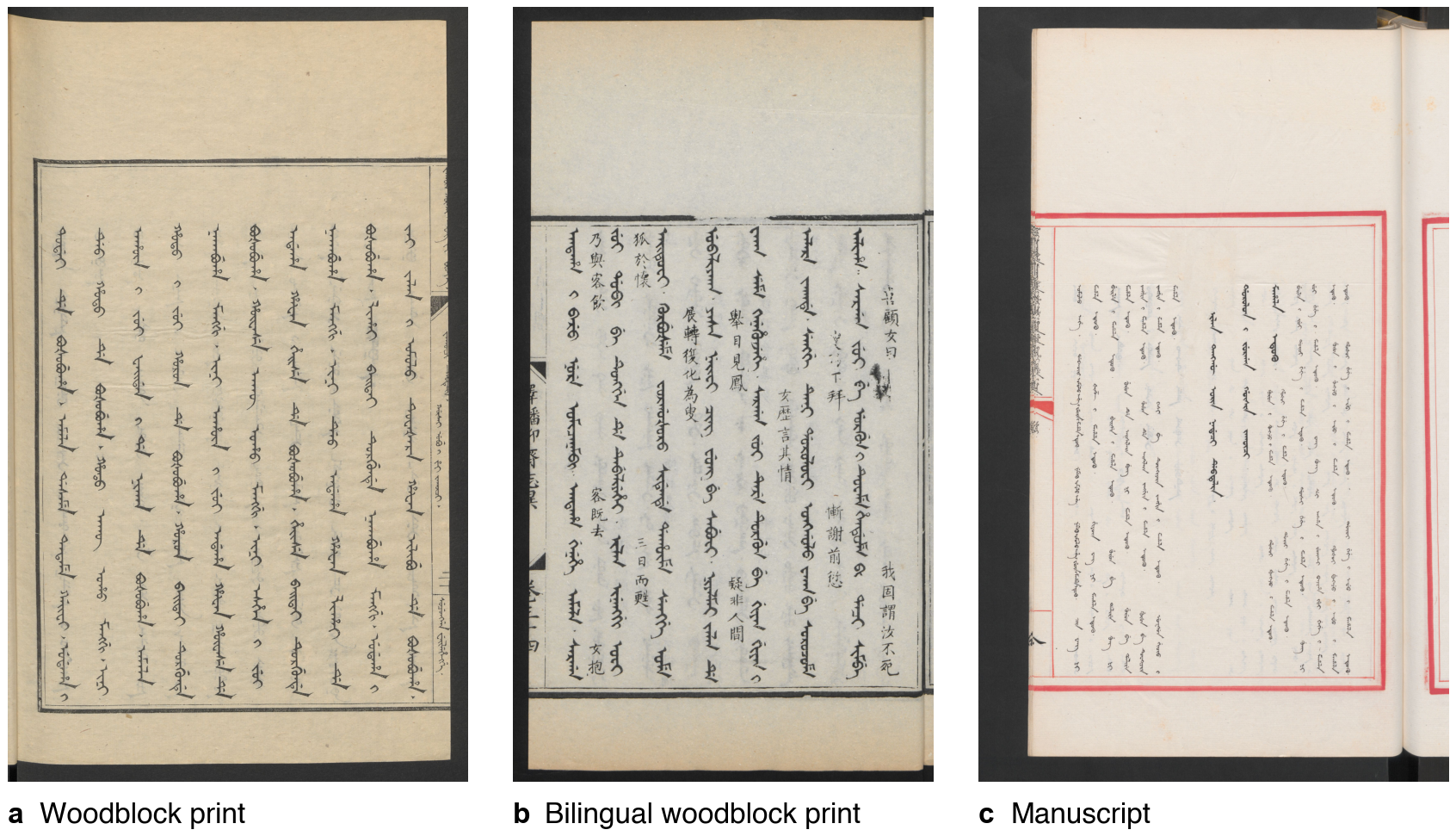}
\caption{\textbf{Sample pages of historical Manchu documents.} \textbf{a},~\emph{General History of the Eight Banners}, \protect\sbbpage{PPN337138599X}{0733}{PPN337138599X, image~733}; \textbf{b},~\emph{Strange Tales from a Chinese Studio}, \protect\sbbpage{PPN3308101262}{0300}{PPN3308101262, image~300}; \textbf{c},~\emph{Collected Statutes and Precedents of the Great Qing}, \protect\sbbpage{PPN1725193817}{0020}{PPN1725193817, image~20}. Source: Staatsbibliothek zu Berlin -- Preu\ss ischer Kulturbesitz, \protect\url{https://digital.staatsbibliothek-berlin.de}.}
\end{figure}

Despite the growing availability of digitized sources, most Manchu texts remain difficult to search and analyze computationally. Optical character recognition (OCR) for Manchu has progressed from character-level classification to word-level recognition using convolutional and recurrent neural networks and, more recently, fine-tuned vision--language models [8--10]. Further progress, however, is limited by the scarcity and restricted public availability of annotated word images [8]. To our knowledge, the largest public dataset is the one deposited in the Science Data Bank by Sun et al., which contains 24,280 images of 2,428 distinct words extracted from books printed between 1733 and 1867 [11]. A smaller set of 753 verified images, cut from handwritten and printed historical documents, was released by Chung and Choi [9]. A much larger corpus, MW14850, comprises 124,448 word images of 14,850 lexical units from 13 historical texts, but its data are available only on request [12]. A large, openly available dataset of annotated historical Manchu images has therefore been lacking.

The main obstacle to building larger datasets is the cost of annotation, since few people can read historical Manchu. Bi et al. report that hundreds of volunteers verified MW14850 against Manchu dictionaries [12]. Our previous work pointed to a way around this cost. Three Manchu word recognizers of different architectures, trained on synthetic and historical images, made largely complementary errors. On the real-world test set of Chung and Choi, they agreed on 686 of the 753 images, and 680 (99.1\%) of these agreed readings were correct [10]. This suggests that a reading shared by all three recognizers can be accepted as a label without manual transcription.

Tanggv Tumen (Manchu \emph{tanggū tumen}, `one million') applies this approach at scale. It contains 1,016,135 annotated historical Manchu word images representing 30,091 word forms (distinct romanized spellings), drawn from 15 titles in the digitized collection of the SBB [7] (Fig.~2). The sources comprise printed works from the mid-seventeenth through the nineteenth century, covering different genres and printing styles, and one manuscript. All are in the standard Manchu script. The dataset retains the word images, their transcriptions in M\"ollendorff romanization, the original recognizer outputs, and source references.

\begin{figure}[p]
\centering
\makebox[\textwidth][c]{\includegraphics[width=1.07\textwidth,height=0.92\textheight,keepaspectratio]{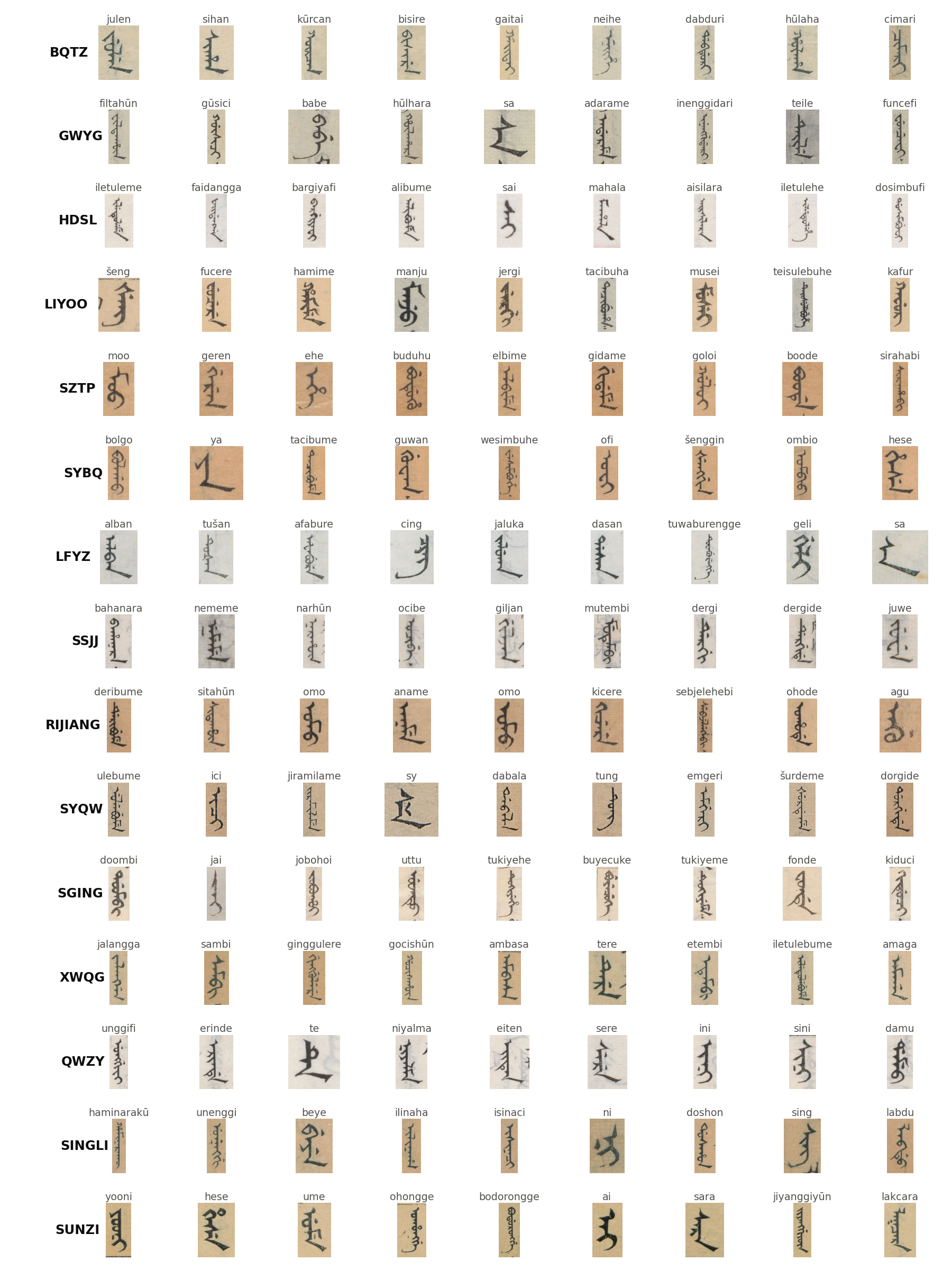}}
\caption{\textbf{Examples of word images from each of the 15 source titles.} Source: Staatsbibliothek zu Berlin -- Preu\ss ischer Kulturbesitz.}
\end{figure}

To test the dataset's utility for training, we trained a convolutional recurrent neural network (CRNN), Tanggv-CRNN, on the dataset and evaluated the model on Tanggv-OOD (OOD, out-of-distribution), an external validation set of 3,123 historical word images from handwritten and printed sources. Tanggv-CRNN reached 97.9\% word accuracy on this set. Both the model and the validation set are released with the dataset.

Tanggv Tumen provides training data for Manchu word recognition and can be included in the training of general-purpose multimodal large language models, so that they learn to read Manchu alongside other scripts. With Tanggv-OOD as a fixed external validation set, it also supports the evaluation of OCR models across historical texts, printing styles and handwriting. Recognizers trained on it can help make digitized Manchu sources searchable, widening access to the written record of a critically endangered language. Its source-linked word images may also serve research on historical typography, orthographic variation, and the computational analysis of Manchu-language sources.

\section*{Methods}
Tanggv Tumen was constructed through page acquisition, word detection, transcription, word selection, and targeted review (Fig.~3), followed by a data split. In addition, we constructed Tanggv-OOD, an external validation set of historical Manchu word images.

\begin{figure}[!htb]
\centering
\includegraphics[width=\textwidth]{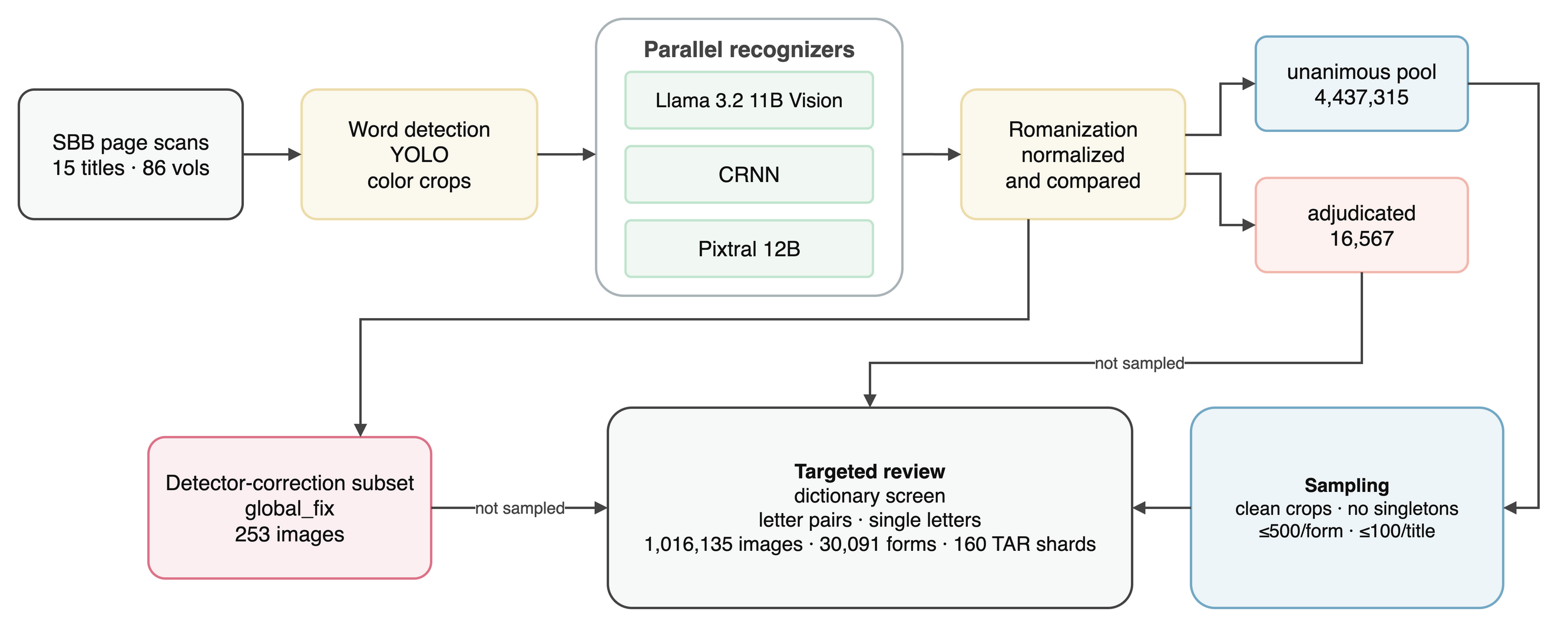}
\caption{\textbf{Construction of Tanggv Tumen.} Detected words were transcribed by three recognizers; images with identical normalized readings were marked \emph{unanimous}, selected disagreements were adjudicated and merged-word crops relabeled; \emph{unanimous} images were sampled for diversity, and the retained images passed through targeted reviews of known error classes.}
\end{figure}

\subsection*{Page acquisition}
The source material comprises 15 Manchu-language titles held by the SBB (Table~1). Fourteen are woodblock prints and one is a manuscript; together they span the mid-seventeenth through the nineteenth century. The sources cover several genres of Qing Manchu literature, including imperial lectures, translations of Chinese classics, administrative compendia and regulations, edict collections, genealogies, language instruction, and literary translation. Nine titles are monolingual and six are bilingual Manchu--Chinese editions, of which only the Manchu text was detected.

Full-resolution page images were obtained through the SBB's International Image Interoperability Framework (IIIF) service. The associated METS/MODS records provided page identifiers, page order, and bibliographic metadata.

\begin{table}[!htb]
\caption{\textbf{Source titles used to construct Tanggv Tumen.} Shelf marks and dates are those stated in the SBB catalog records. Century estimates are given for undated prints. Page counts include only pages that contributed at least one word image. Volumes: digitized volumes of the SBB used / available for the title. Word forms are counted within each title; the total is the number of distinct forms in the whole dataset, since many forms occur in more than one title.}
\footnotesize
\setlength{\tabcolsep}{3.5pt}
\begin{tabular}{@{}l L{3.3cm} L{1.8cm} L{1.35cm} L{1.5cm} L{1.2cm} R{1.0cm} R{1.45cm} R{1.0cm}@{}}
\toprule
Code & Title & Shelf mark & Date & Form & Volumes used / digitized & Pages & Images & Word forms \\
\midrule
BQTZ & \cjk{八旗通志初集} General History of the Eight Banners, first collection & Libri sin. N.S. 1916 & 1739 & Print & 23 / 23 & 23,928 & 189,875 & 20,062 \\
GWYG & \cjk{御製古文淵鑑} Imperially Commissioned Mirror of Ancient Prose & Libri sin. N.S. 875 & 1685 & Print & 6 / 6 & 10,187 & 180,394 & 14,120 \\
HDSL & \cjk{欽定大清會典事例} Collected Statutes and Precedents of the Great Qing & Pekinger Slg. 3a & c.~1818 & Manuscript & 40 / 40 & 8,400 & 137,346 & 7,875 \\
LIYOO & \cjk{擇繙聊齋志異} Strange Tales from a Chinese Studio, bilingual & 4° 41322 ROA & 1847 & Print & 1 / 1 & 3,017 & 84,144 & 9,232 \\
SZTP & \cjk{八旗滿洲氏族通譜} Comprehensive Genealogy of the Manchu Clans of the Eight Banners & Libri sin. N.S. 1541 & 1745 & Print & 4 / 4 & 4,278 & 83,188 & 10,902 \\
SYBQ & \cjk{清文上諭八旗} Edicts to the Eight Banners & Moellendorff 81-a/b & 18th c. \mbox{(undated)} & Print & 1 / 1 & 1,857 & 69,429 & 7,234 \\
LFYZ & \cjk{欽定理藩院則例} Regulations of the Court of Colonial Affairs & Libri sin. N.S. 1896 & 1849 & Print & 2 / 2 & 4,193 & 61,347 & 4,860 \\
SSJJ & \cjk{四書集註} Collected Commentaries on the Four Books, bilingual & Moellendorff 34a/b & 19th c. \mbox{(undated)} & Print & 1 / 1 & 1,651 & 60,317 & 7,460 \\
RIJIANG & \cjk{日講四書解義} Daily Lectures on the Four Books, juan 13--26 of 26 & Libri sin. N.S. 1546 & 1677 & Print & 2 / 4 & 2,252 & 54,694 & 6,619 \\
SYQW & \cjk{上諭旗務議覆} Edicts and Memorials on Banner Affairs & Moellendorff 83-a/b & 1725 & Print & 1 / 1 & 809 & 39,255 & 4,522 \\
SGING & \cjk{詩經} Book of Odes & 4° 39100 ROA & 1654 & Print & 1 / 1 & 864 & 21,622 & 3,695 \\
XWQG & \cjk{薛文清公先生要語} Essential Sayings of Master Xue Wenqing, bilingual & Moellendorff 48 & 1801 & Print & 1 / 1 & 334 & 10,638 & 2,530 \\
QWZY & \cjk{清文指要} Essentials of the Manchu Language, bilingual & Moellendorff 11 & 19th c. \mbox{(undated)} & Print & 1 / 1 & 272 & 10,029 & 2,855 \\
SINGLI & \cjk{滿漢合璧性理} Nature and Principle, bilingual & Moellendorff 52 & 1732 & Print & 1 / 1 & 321 & 8,801 & 1,788 \\
SUNZI & \cjk{翻譯孫子兵法} The Art of War, bilingual & Moellendorff 96 & 1846 & Print & 1 / 1 & 178 & 5,056 & 1,479 \\
\midrule
\textbf{Total} & & & & & \textbf{86 / 88} & \textbf{62,541} & \textbf{1,016,135} & \textbf{30,091} \\
\bottomrule
\end{tabular}
\end{table}

\subsection*{Word detection and cropping}
Words were located on each page image by YOLOv8 detectors fine-tuned to detect individual Manchu words (Fig.~4a,b); the detector version and its confidence threshold varied between titles. Each box was expanded by 5\% of its width and height on all sides and cropped from the original color image. The crops were saved as lossless PNG files and are released as cropped. Boxes marked as artifacts during review and other non-word boxes were excluded, leaving 5,654,017 word images across the 15 titles.

\subsection*{Transcription}
Each word image was transcribed independently by three labeling recognizers: a Llama 3.2 11B Vision model [13], a Pixtral 12B model [14], and a convolutional recurrent neural network (CRNN) [15]. The recognizers were trained on mixtures drawn from the synthetic word images that form the training split of the dataset of Chung and Choi [9], the Science Data Bank dataset of Sun et al. [11], and further historical word images collected by the authors. The CRNN was updated during the project, and some titles were labeled with a newer version of the same design.

The two vision--language models output Manchu script with its M\"ollendorff romanization; the CRNN outputs Manchu script, which was transliterated. The three romanizations were compared after normalization (Unicode NFC, lower case, aspiration marker folded to an apostrophe), and this normalized form is the word-form key used throughout the dataset. Figure~4c shows examples of words on which the three readings agreed and on which they did not.

\begin{figure}[!htb]
\centering
\includegraphics[width=\textwidth]{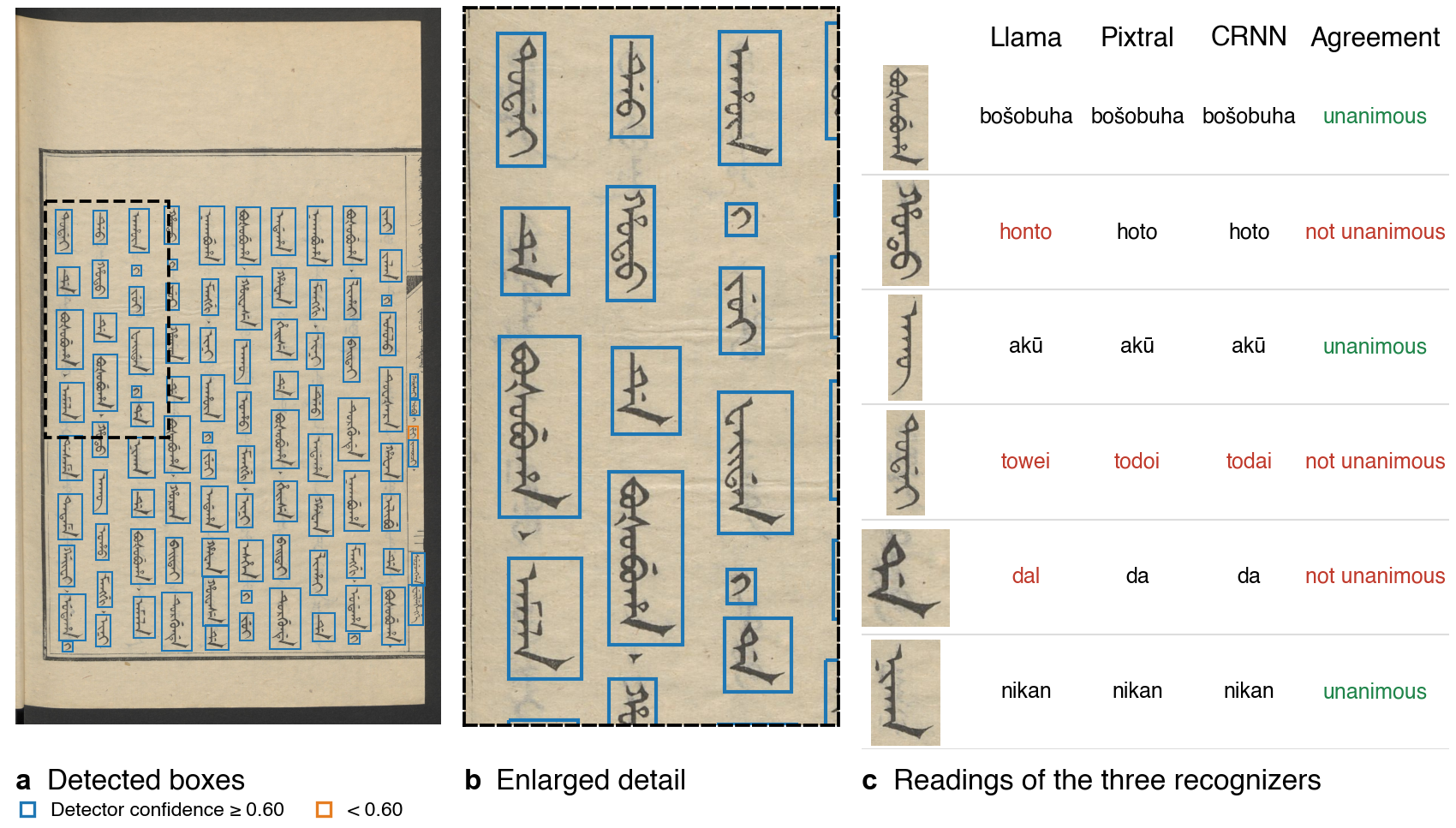}
\caption{\textbf{Word detection and transcription process.} Source: Staatsbibliothek zu Berlin -- Preu\ss ischer Kulturbesitz (the page of Fig.~1a).}
\end{figure}

\subsection*{Word selection}
A total of 5,654,017 word images were transcribed, of which 4,437,315 (78.5\%) received an identical normalized reading from all three recognizers. These images are marked \emph{unanimous} under the unanimity rule. Images with conflicting readings were set aside, with two exceptions.

First, through review of the recognizer disagreements, the authors identified 433 word forms prone to systematic recognition errors, determined the correct reading for each form, and applied it to all images of that form on which the recognizers disagreed; these 16,567 images are marked \emph{adjudicated}. Second, in some cases the detector had merged two adjacent words, often a short grammatical particle and its neighbor, into a single crop. Such cases were noticed while adjudicating one title and searched for across it. All 260 such crops were reviewed; 7 found wrong were excluded and the remaining 253 were relabeled with their two-word readings; these are marked \emph{global\_fix}.

The \emph{unanimous} images were further selected in three steps. First, only clean crops were used, that is, crops lying more than 5\% of the page width from the left and right page edges, not above the text frame, and with a detector confidence of at least 0.60. Second, word forms with only one clean crop in the whole collection were excluded, since an early review of the vocabulary found that misread letters and segmentation errors concentrated among such singletons. Of the 50,521 word forms represented among the \emph{unanimous} images, 29,981 had at least two clean crops and were eligible. Third, to increase lexical and source diversity, at most 500 images of each eligible form were retained across the collection and at most 100 from any one title, allocated across its volumes as evenly as their supply allowed and taken at even intervals through each volume's page sequence, so that repeated words did not cluster on consecutive pages. The selection was deterministic; the resulting quotas are released as \texttt{allocation\_plan.csv}. \emph{Adjudicated} and \emph{global\_fix} images were included without this selection. The sampled \emph{unanimous} images, together with the \emph{adjudicated} and \emph{global\_fix} images, then underwent targeted review.

\subsection*{Targeted review}
During final dataset assembly, the authors conducted targeted reviews of three groups of candidate images in which errors could plausibly survive the unanimity rule.

The first group was identified through a dictionary screen. A unanimous misreading may produce a form one letter away from a dictionary word, merge two words, or yield a form absent from the dictionary. Every word form was therefore compared with the Qing dictionary \emph{Enlarged and Revised Mirror of the Manchu Language} (\cjk{御製增訂清文鑑}) [16], allowing for inflectional suffixes. For the 702 sufficiently frequent flagged forms, 4 images each were examined, 2,808 in all; of the 139 found incorrect, 126 were excluded and 13 were corrected.

The second group consisted of word forms containing visually confusable letter pairs, particularly \emph{sy/se} and \emph{ts/dz}. Up to 16 images of each of 31 such word forms, 455 in all, were examined. Misread images were corrected, as were all images of the forms whose sampled images were all misread and of one further form found misread in the random audit.

The third group comprised all images labeled with a single vowel letter. Such labels can arise when the detector boxes only a fragment of a word and all three recognizers consistently read that fragment as a single character. Images labeled \emph{i} or \emph{u} were confirmed, whereas most images labeled \emph{e} or \emph{o}, and a small number labeled \emph{a}, were excluded.

The 384 corrected images keep their \texttt{source} value and are marked \texttt{relabelled} in \texttt{review\_status}, while the original recognizer outputs are retained in the manifests. After targeted review, the final dataset contained 1,016,135 word images representing 30,091 word forms: 999,315 \emph{unanimous}, 16,567 \emph{adjudicated}, and 253 \emph{global\_fix} images (Fig.~5).

\begin{figure}[!htb]
\centering
\includegraphics[width=\textwidth]{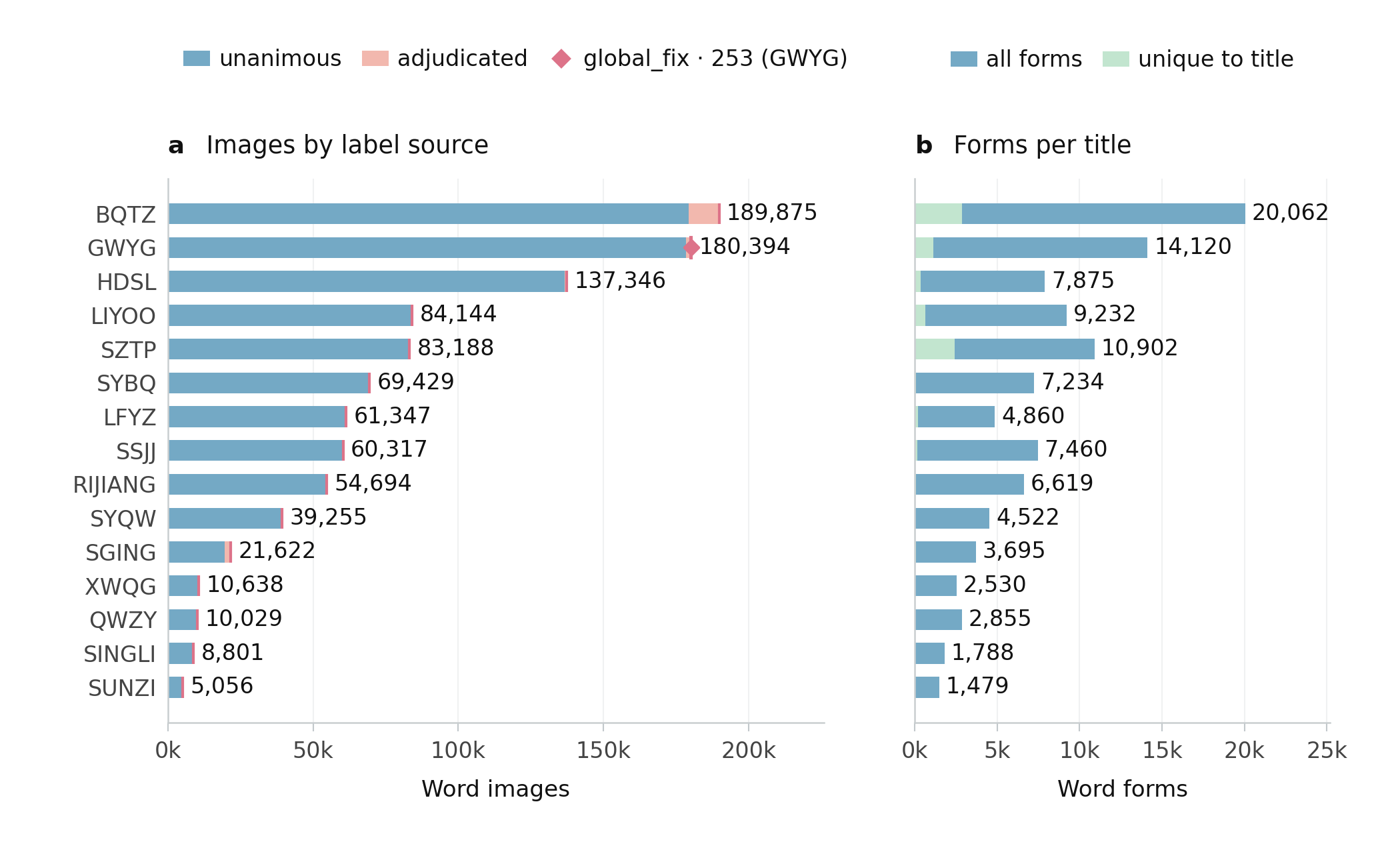}
\caption{\textbf{Composition of the dataset by source title.} \textbf{a},~Word images per title by label source. \textbf{b},~Word forms per title; mint green marks forms that occur in no other title.}
\end{figure}

\subsection*{Data split}
The dataset was divided into training, validation, test, and unseen-word test partitions using random seed 2026. The unseen-word test partition contains all 2,099 images of 300 word forms occurring between 3 and 20 times in the dataset. The validation and test partitions contain 4,997 and 9,999 images, respectively, sampled at one image per selected word form within each title, in proportion to each title's share of the dataset. The remaining 999,040 images form the training partition. Validation and test splitting was performed at the image level, so those partitions share titles and volumes with the training partition.

\FloatBarrier
\subsection*{Tanggv-OOD}

Tanggv-OOD is an external validation set intended for benchmarking. It contains 3,123 word images in two parts, both labeled from published transcriptions that were checked by the authors.

The memorial part, 2,444 images, was cut from 19 manuscript palace memorials of the National Palace Museum, Taipei, dated 1719--1724 [17]. Their romanized transcriptions come from published materials: 5 on the Talkiyan Honin Jai blog [18] and 14 in Kawachi's annotated edition of the Yongzheng memorials [19]. Words were detected with a YOLOv8 detector, and the published transcription was aligned to the detected words. The crops were then checked against the page image and the label was corrected wherever the alignment and the page disagreed.

The re-cropped part, 679 images, is based on the 753-image real-world test set of Chung and Choi [9], with its published labels corrected where found wrong, re-cropped in color from the original page images. Seventy-four of its crops, from three pages of the \emph{General History of the Eight Banners} (PPN3371387054), also occur in Tanggv Tumen and were removed, so that no image appears in both sets. The remaining 70 images from these pages are different words from pages that also contribute to Tanggv Tumen. The 495 candidate crops excluded from the two parts are listed, with the reason for each, in the record [20]. The sources of both parts are listed in Table~2.

\begin{table}[!htb]
\caption{\textbf{Sources of Tanggv-OOD.} Docs, documents.}
\small
\begin{tabular}{@{}L{9.0cm} L{3.1cm} r r@{}}
\toprule
Source & Form & Docs & Images \\
\midrule
\multicolumn{4}{@{}l}{\emph{Memorial part}} \\
Manchu palace memorials (\cjk{宮中檔滿文奏摺}) [17] & manuscript & 19 & 2,444 \\
\midrule
\multicolumn{4}{@{}l}{\emph{Re-cropped part, from the test set of Chung and Choi [9]}} \\
Manchu palace memorials (\cjk{宮中檔滿文奏摺}) [17] & manuscript & 3 & 169 \\
\emph{Veritable Records of the Taizong Emperor}, Manchu edition (\cjk{大清太宗文皇帝滿文實錄}), vol.~5 [17] & manuscript & 1 & 159 \\
\emph{Old Manchu Archives from the Grand Secretariat} (\cjk{內閣藏本滿文老檔}), vol.~8 [21] & manuscript, facsimile & 1 & 134 \\
Meadows, \emph{Translations from the Manchu} [22] & print & 1 & 147 \\
\emph{General History of the Eight Banners, first collection} (\cjk{八旗通志初集}), vol.~178 & print & 1 & 70 \\
\midrule
\textbf{Total} & & \textbf{26} & \textbf{3,123} \\
\bottomrule
\end{tabular}
\end{table}

\section*{Data Records}
Tanggv Tumen is deposited on Zenodo under a CC BY-NC-SA 4.0 license as 22 files (53.9 GB) in two linked records [23,24]: 15 TAR archives, one per source title, holding the 160 image shards; \texttt{SBB1M\_manifests.zip} with the 98 manifests; \texttt{SBB1M\_registry.zip} with the word registry, per-title word counts, selection plan, summary statistics, and data split; \texttt{SBB1M\_wordlists.zip} with the word-frequency lists; MD5 checksum lists for the dataset, the shards, and the manifests; and a README. The archive for GWYG, the largest of the 15 (12.9 GB), is held in the second record [24] because the files together exceed the storage quota of a single Zenodo record; the checksum lists and README in the main record [23] cover it as well.

\subsection*{Word images}
The 1,016,135 word images are stored as PNG files in 160 uncompressed TAR shards, packed into the 15 title archives; each title archive unpacks to its shards, which are read without further unpacking. Shards are named \texttt{<CODE>\_<PPN>\_<nnn>.tar}, where \texttt{<CODE>} is the title code used in Table~1, \texttt{<PPN>} is the SBB catalog identifier of the digitized volume, and \texttt{<nnn>} is a sequential shard number. Each shard contains at most 10,000 images from a single volume. The images have a median width of 118 pixels (5th--95th percentile 71--179) and a median height of 254 pixels (135--423).

Each image is named by its sample identifier, \texttt{<CODE>\_<PPN>\_<page>\_<row>.png}, which records the title, volume, eight-digit page number of the SBB scan, and row of the detected word in the volume's OCR table. For example, \texttt{SUNZI\_PPN3306130974\_00000016\_438.png}, stored in \texttt{SUNZI\_PPN3306130974\_000.tar}, identifies row 438 from page 16 of \emph{The Art of War}. The sample identifier links each image to its manifest record and source page in the SBB digital collection.

\subsection*{Manifests}
The 98 files \texttt{<CODE>\_<PPN>\_manifest.csv}, one per digitized volume except for RIJIANG, whose two volumes the SBB delivers as 14 separate documents, occupy 56~MB zipped and contain one row per image. Their 20 fields are described in Table~3. The \texttt{label} field records the M\"ollendorff romanization of the word, while \texttt{label\_norm} records its normalized form and serves as the word-form key throughout the dataset. Labels use the M\"ollendorff romanization: the Latin letters, \emph{ū}, \emph{š} and \emph{ž}, the apostrophe of \emph{k'}, \emph{g'}, \emph{h'}, and a space between the words of a multiword label. The original outputs of all three recognizers are retained, so the agreement filtering can be inspected.

\begin{table}[!htb]
\caption{\textbf{Fields in the volume-level manifest files.}}
\small
\begin{tabular}{@{}l L{11.5cm}@{}}
\toprule
Column & Content \\
\midrule
\texttt{sample\_id} & Unique image identifier \\
\texttt{shard} & TAR shard containing the image \\
\texttt{label} & Word label in M\"ollendorff romanization; a space indicates a multiword label \\
\texttt{label\_norm} & Normalized label used as the word-form key \\
\texttt{source} & \texttt{unanimous}, \texttt{adjudicated}, or \texttt{global\_fix} (see Methods) \\
\texttt{corpus} & Source-title code \\
\texttt{ppn} & SBB catalog identifier \\
\texttt{page\_name} & Source-page identifier \\
\texttt{csv\_row} & Row of the word in the volume's OCR table \\
\texttt{llama} & Raw Llama recognizer output \\
\texttt{crnn} & CRNN recognizer output, romanized, before normalization \\
\texttt{pixtral} & Raw Pixtral recognizer output \\
\texttt{conf} & Word-detector confidence, comparable within a title \\
\texttt{flag\_edge} & Whether the box lies within 5\% of the page width from a side edge or above the text frame \\
\texttt{flag\_overlap} & Overlap with another detected box: empty, \texttt{duplicate}, \texttt{merged\_pair}, or \texttt{unclear} \\
\texttt{multiword} & Whether the label contains a space \\
\texttt{review\_status} & Review status: empty, \texttt{ok} (confirmed in review), or \texttt{relabelled} (label corrected in review) \\
\texttt{crop\_src} & Source used for cropping (\texttt{crops\_color} or \texttt{crops}; both contain continuous-tone color images) \\
\texttt{md5} & MD5 checksum of the PNG file \\
\texttt{review\_note} & Free-text review note, empty for most images \\
\bottomrule
\end{tabular}
\end{table}

For example, the record for \texttt{SUNZI\_PPN3306130974\_00000016\_438.png} has the label \emph{de} and normalized label \emph{de}. Its three recognizer outputs are DE, de, and DE for Llama, CRNN, and Pixtral, respectively, and the detector confidence is 0.954. The record further identifies the title as SUNZI, the volume as PPN3306130974, and the page as PPN3306130974-00000016.

\subsection*{Registry and data split}
The file \texttt{word\_registry.csv} lists every word form with its image counts by source and title, while \texttt{word\_counts\_by\_corpus.csv} summarizes the same counts by title. \texttt{allocation\_plan.csv} records the per-form quotas used during word selection, and \texttt{SBB1M\_wordlists.zip} contains the complete word-frequency lists from which the selected dataset was drawn.

The file \texttt{split\_crnn\_v2\_2026-10-28.csv} assigns each of the 1,016,135 images to one of four fixed partitions by \texttt{sample\_id}: 999,040 training images, 4,997 validation images, 9,999 test images, and 2,099 images in the unseen-word test partition.

\subsection*{Associated model and validation data}
Tanggv-CRNN, the CRNN word recognizer trained on the Tanggv Tumen training partition, is deposited on Zenodo [25] as a PyTorch checkpoint with an inference script, the romanization module, a scoring script that evaluates the checkpoint on Tanggv-OOD and reports word accuracy and character error rate, and the validation, test and unseen-word test scores of every training epoch.

Tanggv-OOD is deposited on Zenodo [20]. It contains 3,123 color word images representing 1,672 word forms, cut from the sources listed in Table~2; a CSV recording the label and source page of each image; and a list of the 495 candidate images excluded, with the reason for each.

\section*{Technical Validation}
The dataset was validated in three ways. First, a random audit measured the accuracy of the labels in Tanggv Tumen. Second, a test on external material measured the accuracy of the unanimity rule, by which labels were assigned. Third, recognition experiments tested whether a recognizer trained on the dataset generalizes to unseen word forms and to documents outside it.

\subsection*{Random audit of label accuracy}
Label accuracy was measured by a random audit of the dataset as a whole. A sample of 500 images, drawn uniformly at random (seed 2026) from the assembled dataset, was examined against the word images. Of these, 496 were correct, 3 wrong and 1 uncertain; counting the uncertain image as an error gives an image-level label accuracy of 99.2\%. One of the three wrong images, a letter-pair misreading, was corrected in the letter-pair review; the other two and the uncertain image were excluded. The audit was taken during the targeted reviews, before the letter-pair and single-letter reviews. The figure hence describes the dataset before those corrections.

\subsection*{External test of the unanimity rule}
Tanggv Tumen is built on the earlier finding that three recognizers of different architectures make complementary errors and that their unanimous reading is highly accurate [10]. To verify this rule, the labeling recognizers were run on Tanggv-OOD, which contains no image used to train them, and the images on which all three agreed were scored against its labels (Table~4). Individually the recognizers reached 90.0\% (Llama 3.2 11B Vision), 91.1\% (Pixtral 12B) and 95.3\% (CRNN, newer version). All three recognizers agreed on 2,625 of the 3,123 images (84.1\%). The agreed reading was correct for 2,611 of these images (99.5\%) and wrong for 14. On the memorial images alone, it was correct for 1,988 of 1,999 (99.4\%).

\begin{table}[!htb]
\caption{\textbf{Test of the unanimity rule on Tanggv-OOD [20].} Word accuracy of the three labeling recognizers, the number of images with a unanimous reading, and the accuracy of the unanimous reading on those images.}
\small
\begin{tabular*}{\textwidth}{@{\extracolsep{\fill}}l r r r@{}}
\toprule
 & Memorial (2,444) & Re-cropped (679) & All (3,123) \\
\midrule
Llama 3.2 11B Vision & 0.8834 & 0.9588 & 0.8998 \\
Pixtral 12B & 0.8969 & 0.9602\textsuperscript{a} & 0.9107\textsuperscript{a} \\
CRNN\textsuperscript{b} & 0.9489 & 0.9691 & 0.9533 \\
Images with a unanimous reading & 1,999 (81.8\%) & 626 (92.2\%) & 2,625 (84.1\%) \\
Accuracy of the unanimous reading & 0.9945 & 0.9952 & 0.9947 \\
\bottomrule
\end{tabular*}
\par\vspace{2pt}{\footnotesize\raggedright Word accuracy is the share of images whose normalized reading equals the label. For this table, variation selectors and edge punctuation were also removed and \emph{w} and \emph{f} were unified before comparison. \textsuperscript{a}The Pixtral checkpoint was selected on the test set from which these images were re-cropped, so this score is not an independent estimate. \textsuperscript{b}The newer CRNN version, used for the later titles.\par}
\end{table}

\subsection*{Recognition experiments}
The recognition experiments test whether the dataset serves its intended use, training a recognizer for historical Manchu, and in doing so provide a computational check on the labels. Tanggv-CRNN was trained on the training partition of Tanggv Tumen alone. It follows the CRNN design of Shi et al. [15] (9 convolutional layers, a 4-layer bidirectional LSTM and CTC output; 12.1 million parameters) and was trained from scratch for 20 epochs on grayscale word images. The full configuration is given in the Tanggv-CRNN record [25]. The checkpoint after the final epoch is released [25] together with a scoring script that reproduces its score on Tanggv-OOD.

Tanggv-CRNN was subsequently evaluated on the validation, test and unseen-word test partitions of Tanggv Tumen and on Tanggv-OOD. The validation and test partitions test whether the labels are consistent enough to be learned; the unseen-word test partition tests whether what is learned generalizes to word forms outside the training vocabulary; and Tanggv-OOD tests whether it generalizes to documents outside the dataset.

The evaluation material shares no image with the training partition, and no word form in the unseen-word test partition occurs in training. The scores on all four sets are given in Table~5; they were computed with the released scoring script, which compares reading and label after Unicode NFC normalization, lower-casing and trimming, with spaces kept, and the character error rate (CER) is the total Levenshtein distance between readings and labels divided by the total label length.

\begin{table}[!htb]
\centering
\caption{\textbf{Word accuracy and character error rate (CER) of Tanggv-CRNN on the held-out partitions of the dataset and on the external validation set.} n, number of word images.}
\small
\begin{tabular*}{\textwidth}{@{\extracolsep{\fill}}l r r r@{}}
\toprule
Evaluation set & n & Word accuracy & CER \\
\midrule
Validation partition & 4,997 & 0.9898 & 0.0018 \\
Test partition & 9,999 & 0.9895 & 0.0018 \\
Test, unseen word forms & 2,099 & 0.9747 & 0.0039 \\
Tanggv-OOD [20] & 3,123 & 0.9789 & 0.0045 \\
\bottomrule
\end{tabular*}
\end{table}

Word accuracy exceeded 97\% on all four sets. It was 99.0\% on the validation partition, within 0.1 percentage point of that on the test partition, and 97.5\% on word forms never seen in training. On Tanggv-OOD, which is mostly handwritten, Tanggv-CRNN reaches 97.9\% (97.5\% on the 2,444 memorial images and 99.1\% on the 679 re-cropped test images), and its errors are small and concentrated in a vocabulary that is rare in the dataset. Of the 66 errors, 51 differ from the label by a single character and 15 by two; none is an empty or unrelated reading. More than half (35) involve the syllables used to transcribe Chinese names and titles in Manchu (for example \emph{jy}, \emph{tsung}, \emph{g'ao}, \emph{-boo}, initial \emph{p-}), which are rare in the printed sources of the dataset and frequent in the memorials; the remainder are single-letter confusions typical of handwriting (chiefly \emph{y/i}, \emph{o/u}, \emph{s/z} and \emph{t/d}) and dropped letters. At 97.9\%, Tanggv-CRNN exceeds each of the labeling recognizers evaluated in Table~4, the best of which reaches 95.3\%.

\FloatBarrier
\section*{Usage Notes}
The dataset can be used directly from the TAR shards and CSV manifests. Each manifest row names the shard holding its image, and tools such as Python's \texttt{tarfile} module or \texttt{webdataset} read the shards without unpacking them. Since \emph{na} and \emph{nan} are valid Manchu words, the manifests should be read without treating these strings as missing values. The \texttt{ppn} and \texttt{page\_name} fields locate each image in the SBB digital collection; for example, the IIIF description of page PPN3306130974-00000016 is served at \url{https://content.staatsbibliothek-berlin.de/dc/PPN3306130974-00000016/info.json}. We recommend reserving the test and unseen-word test partitions of the fixed split for final evaluation, so that results are comparable across studies.

For recognition training, \texttt{label} is the transcription and \texttt{label\_norm} the word form. The three recognizer outputs allow model agreement and systematic errors to be studied, the \texttt{source} field separates the 999,315 \emph{unanimous} images from the \emph{adjudicated} and \emph{global\_fix} ones, and \texttt{review\_status} identifies the labels corrected in review. Users should allow for a small residual label error, chiefly among visually similar letters: on external material the unanimous reading was wrong for 0.5\% of images, and verification relied on targeted review and a random audit by the authors.

The manifest fields also allow the dataset to be subset or re-weighted: by word form (\texttt{label\_norm}), for example to balance form frequencies; by title (\texttt{corpus}), to train on or hold out a single title or printing style; and by label origin and crop quality (\texttt{source}, \texttt{review\_status}, \texttt{conf}, \texttt{flag\_edge}, \texttt{flag\_overlap}).

The word images retain their native resolution and color and were not rotated, binarized, or resized. Tanggv-CRNN expects images rotated 90\textdegree\ counterclockwise, converted to grayscale, fitted within 480 $\times$ 64 pixels without upscaling, and padded with white. The accompanying inference script performs these transformations automatically.

The dataset and the model are released under the CC BY-NC-SA 4.0 license, the license under which the SBB provides part of the source scans. The annotations of Tanggv-OOD are released under the CC BY 4.0 license; the images of Tanggv-OOD are reproduced under the terms of their holders (see the record [20]). Users should cite this article. Redistributed images should carry the Staatsbibliothek zu Berlin catalog record (PPN) given in each manifest row; users of the re-cropped part of Tanggv-OOD should also cite Chung and Choi [9]; images from the National Palace Museum must carry the credit required by the Museum's notes on use [26].

\section*{Data Availability}
The dataset [23,24], Tanggv-CRNN [25], and Tanggv-OOD [20] are deposited on Zenodo at \url{https://doi.org/10.5281/zenodo.23668714} and \url{https://doi.org/10.5281/zenodo.23993527}, \url{https://doi.org/10.5281/zenodo.23690920}, and \url{https://doi.org/10.5281/zenodo.23690924}. The source page scans are held by the Staatsbibliothek zu Berlin and are identified in every manifest row by catalog identifier (PPN) and page number; the source document and page of every Tanggv-OOD image are recorded in the Tanggv-OOD record [20].

\section*{Code Availability}
The scoring script and the romanization module are deposited with Tanggv-CRNN [25] under CC BY-NC-SA 4.0; the script depends on PyTorch, torchvision, Pillow and the files in that record. The procedures and main parameters of dataset construction and model training are described in Methods; the training configuration of Tanggv-CRNN is given in its record [25]. The labeling recognizers have the architectures of our previous work [9,10], whose fine-tuning, training and evaluation code is public: \url{https://github.com/mic7ch1/ManchuAI-OCR} for the vision--language models [9] and \url{https://github.com/mic7ch1/manchu-ocr-synthetic-authentic} for the CRNN [10].

\section*{References}
\begin{enumerate}
\setlength{\itemsep}{2pt}\sloppy
\item Gorelova, L. M. \emph{Manchu Grammar}. Handbook of Oriental Studies, Section 8: Central Asia, Vol. 7 (Brill, 2002). \url{https://doi.org/10.1163/9789047401148}
\item Moseley, C. (ed.) \emph{Atlas of the World's Languages in Danger} 3rd edn (UNESCO Publishing, 2010).
\item Bartlett, B. S. Books of revelations: the importance of the Manchu language archival record books for research on Ch'ing history. \emph{Late Imp. China} \textbf{6}, 25--36 (1985). \url{https://doi.org/10.1353/late.1985.0000}
\item Crossley, P. K. \& Rawski, E. S. A profile of the Manchu language in Ch'ing history. \emph{Harv. J. Asiat. Stud.} \textbf{53}, 63--102 (1993). \url{https://doi.org/10.2307/2719468}
\item Rawski, E. S. Presidential address: reenvisioning the Qing: the significance of the Qing period in Chinese history. \emph{J. Asian Stud.} \textbf{55}, 829--850 (1996). \url{https://doi.org/10.2307/2646525}
\item Elliott, M. C. The Manchu-language archives of the Qing dynasty and the origins of the palace memorial system. \emph{Late Imp. China} \textbf{22}, 1--70 (2001). \url{https://doi.org/10.1353/late.2001.0002}
\item Staatsbibliothek zu Berlin. Manchu-Collection: early and modern prints and manuscripts in Manchu language at the Berlin State Library. \emph{CrossAsia Themenportal} \url{https://themen.crossasia.org/manchu-collection/?lang=en} (2026).
\item Sun, H., Bi, X., Li, H., Qiao, W. \& Chen, Z. A review of ancient Manchu word recognition for low-resource heritage OCR. \emph{npj Herit. Sci.} \textbf{14}, 559 (2026). \url{https://doi.org/10.1038/s40494-026-02760-9}
\item Chung, Y. H. M. \& Choi, D. Fine-tuning vision--language models as OCR systems for low-resource languages: a case study of Manchu. \emph{Comput. Humanit. Res.} \textbf{2}, e20 (2026). \url{https://doi.org/10.1017/chr.2026.10042}
\item Chung, Y. H. M. \& Wang, H. Combining synthetic and real data for low-resource historical OCR: a Manchu case study. Preprint at \url{https://arxiv.org/abs/2609.11495} (2026).
\item Sun, H., Tao, W. \& Bi, X. A dataset of Manchu ancient book words for OCR. \emph{Science Data Bank} \url{https://doi.org/10.57760/sciencedb.25676} (2026).
\item Bi, X., Tao, W., Chen, Z. \& Sun, H. SCC$^{3}$: a novel structure-connected cognition cube network for Manchu word recognition. \emph{Expert Syst. Appl.} \textbf{297}, 129374 (2026). \url{https://doi.org/10.1016/j.eswa.2025.129374}
\item Grattafiori, A. et al. The Llama 3 herd of models. Preprint at \url{https://arxiv.org/abs/2407.21783} (2024).
\item Agrawal, P. et al. Pixtral 12B. Preprint at \url{https://arxiv.org/abs/2410.07073} (2024).
\item Shi, B., Bai, X. \& Yao, C. An end-to-end trainable neural network for image-based sequence recognition and its application to scene text recognition. \emph{IEEE Trans. Pattern Anal. Mach. Intell.} \textbf{39}, 2298--2304 (2017). \url{https://doi.org/10.1109/TPAMI.2016.2646371}
\item Fuheng (\cjk{傅恆}) et al. (eds) \emph{Han i araha nonggime toktobuha Manju gisun i buleku bithe} (\cjk{御製增訂清文鑑}) [Imperially commissioned enlarged and revised mirror of the Manchu language] (1771).
\item National Palace Museum. Gongzhongdang Manwen zouzhe (\cjk{宮中檔滿文奏摺}) [Manchu palace memorials] and Da Qing Taizong Wen huangdi Manwen shilu (\cjk{大清太宗文皇帝滿文實錄}) [Veritable records of the Taizong Emperor, Manchu edition], Vol. 5. \emph{Qingdai dang'an jiansuo xitong} (\cjk{清代檔案檢索系統}) [Qing dynasty archives database] \url{https://qingarchives.npm.edu.tw/} (2026).
\item Talkiyan Honin Jai (\cjk{電羊齋}). \emph{Talkiyan Honin Jai hacingga ejebun} (\cjk{電羊齋雑記}) [Miscellaneous notes of Talkiyan Honin Jai] \url{https://talkiyanhoninjai.net/} (2026).
\item Kawachi, Y. (\cjk{河内良弘}). Man-Kan g\={o}heki Y\={o}sei-ch\={o} s\={o}sh\={o} yakuch\={u} (\cjk{満漢合璧雍正朝奏摺訳注}) [Annotated translation of the bilingual Manchu--Chinese memorials of the Yongzheng reign]. \emph{Ky\={o}to Daigaku Bungakubu Kenky\={u} Kiy\={o}} [Memoirs of the Faculty of Letters, Kyoto University] \textbf{31}, 51--176 (1992). \url{https://hdl.handle.net/2433/73055}
\item Chung, Y. H. M. \& Wang, H. Tanggv-OOD: validation set for historical Manchu word recognition. \emph{Zenodo} \url{https://doi.org/10.5281/zenodo.23690924} (2026).
\item Wu, Y., Zhang, Y. \& Editorial Committee of Neige cangben Manwen laodang (eds) \emph{Neige cangben Manwen laodang} (\cjk{內閣藏本滿文老檔}) [Old Manchu archives from the Grand Secretariat] 20 vols (Liaoning minzu chubanshe, 2009).
\item Meadows, T. T. \emph{Translations from the Manchu: With the Original Texts, Prefaced by an Essay on the Language} (Press of S. Wells Williams, 1849).
\item Chung, Y. H. M. \& Wang, H. Tanggv Tumen: one million annotated historical Manchu word images from the Staatsbibliothek zu Berlin. \emph{Zenodo} \url{https://doi.org/10.5281/zenodo.23668714} (2026).
\item Chung, Y. H. M. \& Wang, H. Tanggv Tumen, part 2: one million annotated historical Manchu word images from the Staatsbibliothek zu Berlin. \emph{Zenodo} \url{https://doi.org/10.5281/zenodo.23993527} (2026).
\item Chung, Y. H. M. \& Wang, H. Tanggv-CRNN: CRNN word recognizer for historical Manchu trained on Tanggv Tumen. \emph{Zenodo} \url{https://doi.org/10.5281/zenodo.23690920} (2026).
\item National Palace Museum. Xitong shiyong zhuyi shixiang (\cjk{系統使用注意事項}) [Notes on use]. \emph{Qingdai dang'an jiansuo xitong} (\cjk{清代檔案檢索系統}) [Qing dynasty archives database] \url{https://qingarchives.npm.edu.tw/} (2026).
\end{enumerate}

\ifsnapp\else
\section*{Author Contributions}
Y.H.M.C.\ designed the study, built the data pipeline, adjudicated and reviewed the labels, trained and evaluated the model, and wrote the manuscript. H.W.\ contributed to the design of the study and its methods, to the investigation, data curation and figures, and revised the manuscript.
\fi

\ifsnapp\else
\section*{Competing Interests}
The authors declare no competing interests.
\fi

\end{document}